\documentclass{nseJournal}
\usepackage{amsmath}
\usepackage{fullpage}
\usepackage{booktabs}
\usepackage{graphicx}

\begin{document}

\title{Training PINNs to Model the Neutron Flux during a Reactor Transient over a 1-d Slab} %title of paper

% Use the \addAuthor macro to add authors in the order they should appear. The second argument corresponds to
% the affiliation declared below.
% The corresponding author should be wrapped in \correspondingAuthor
\addAuthor{\correspondingAuthor{Jacob Whitehill}}{a}
% The corresponding author's email can be specified using \correspondingEmail
\correspondingEmail{jrwhitehill@wpi.edu}
\addAuthor{Xinyan Wang}{b}
\addAuthor{Stephen Lam}{b}

% Affiliations can be added in the order they should appear. For breaks in addresses, use either \\ or \tabularnewline
\addAffiliation{a}{Worcester Polytechnic Institute\\Department of Computer Science\\100 Institute Road, Worcester MA 01609}
\addAffiliation{b}{University of Massachusetts, Lowell\\Department of Chemical Engineering\\220 Pawtucket St, Lowell, MA 01854}

% Add keywords to appear in Abstract in the order they should appear
\addKeyword{physics informed neural networks (PINNs)}
\addKeyword{neutronics}
\addKeyword{inverse optimization}

\titlePage

\begin{abstract}
We investigate how to apply physics informed neural networks (PINNs) \cite{raissi2019physics} to model the neutron flux over a 1-d slab during 
a reactor transient. In an idealized reactor scenario 
in which the true neutron flux $\phi$ and one-family delayed precursor $C$ can
be derived analytically via a manufactured solution \cite{dawn2026method}, we show that (1) standard PINN training, along with
many variants (such as dynamically reweighted loss terms, different model sizes and designs, and gradient surgery \cite{yu2020gradient}), fails due to the neural network
collapsing to a near-constant solution, even with L-BFGS \cite{liu1989limited} post-training.
Here, successful PINN training is achieved with (2) a multiplicative ansatz for $\phi$ that enforces the initial and boundary conditions by definition along with (3)
decoupling the training of $\phi$ and $C$ by estimating the pre-cursor via Gaussian quadrature.
Using the proposed method, the neutron flux $\phi$ was estimated
with a relative error of less than $2.5\times 10^{-3}$ w.r.t.~ground-truth values. Finally, (4) we show a proof-of-concept of training a single PINN
to estimate the flux over an entire family of possible flux transients and then illustrate how the inverse problem can be solved, using a small set of flux sensors to recover
the specific transient and the full spatiotemporal flux field.
\end{abstract}

\section{Introduction and Related Work}
Physics informed neural networks (PINNs) \cite{raissi2019physics} present an  alternative approach to solving partial differential equations (PDEs) that arise in nuclear engineering, such as the 
neutron transport  and neutron diffusion equations. Standard techniques to solve these equations include finite element and  finite difference methods, the method of characteristics, and nodal methods, which have been implemented in software codes such as MPACT \cite{graham2023mpact}, nTRACER \cite{jung2013ntracer}, and PARCS \cite{downar2010parcs}. Compared to these methods, PINNs hold  the  advantage of being mesh-free, since the set of collocation points input to the neural network
can be decided dynamically and without constraints. Moreover, they enable joint training to satisfy both the governing equations as well as additional training
points at which the solution values are known (e.g., via sparsely deployed sensors); this can be useful for efficiently inferring the underlying physical parameters
of the system to support reactor monitoring and operational decision making. However, in contrast to various other applications of neural networks, PINNs can be very difficult to train due to  stiff physical systems, ill-conditioned  loss functions, and   multi-objective training. More research is thus required before the potential benefits of PINNs for nuclear engineering applications can be fully realized.

In recent years, researchers have applied PINNs to model nuclear reactor physics in a variety of scenarios and for multiple purposes. Miao et al. \cite{miao2025simulating} used PINNs to estimate the vessel wall temperature of a Tokamak due to neutronics heating. Baraldi et al. \cite{baraldi2025physics} used them to model the reactivity of a reactor as a function of temperature and time. Yang et al. \cite{yang2023physics} used PINNs as an eigenvalue solver to estimate the  $K$-eigenvalue of a steady-state neutron diffusion in a reactor with discontinuous physical parameters. Huhn et al. \cite{huhn2023physics} estimated the scalar neutron flux in a two-dimensional phase space (position $x$ in a one-dimensional  material, direction $\mu$) by training PINNs to estimate the angular flux at specific angular directions.  They considered both homogeneous and non-homogeneous materials but did not model time-varying neutron fluxes under reactor transients. Prantikos et al. \cite{prantikos2023physics} trained PINNs to estimate the scalar neutron flux density as well as reactivity during reactor transients. However, their work considers only point kinetics, not space-varying neutron fluxes.

To our knowledge, there has been no previous study that successfully trained PINNs for neutron flux that varies in both space and time, i.e., a reactor transient. Transient analysis is of great importance for safety and licensing purposes, but spatially resolved transient simulations using standard codes are computationally expensive. PINNs, especially when pre-trained on a broad family of possible transient scenarios and when coupled with sparse sensor measurements, offer a potential path toward real-time flux inference that could be useful for online reactor monitoring and control systems as well as in digital twins. Our paper tackles this problem for a simple 1-d slab scenario that nonetheless still poses significant computational challenges.

Specifically, our paper makes the following contributions: (1) We present computational experiments, using a manufactured solution on a 1-d spatial domain on which the ground-truth neutron flux is known, showing that standard PINN architectures and training techniques fail to model a reactor transient. (2) We propose a novel PINN design and training method that enforces the initial and boundary conditions by construction as part of a structured ansatz, and that decouples the estimation of the flux $\phi$ from the neutron precursor $C$ by using Gaussian quadrature to model $C$. Using this approach, we successfully train a PINN for the chosen reactor scenario.  (3) We generalize this PINN to model a parameterizable family of reactor transients.  Then, in a proof-of-concept simulation of inverse optimization, we illustrate how the PINN can be used, when combined with a sparse set of sensor measurements, to identify a specific transient and to estimate the flux over the entire spatiotemporal domain.

\section{Manufactured Solution for Scalar Neutron Flux in 1-D with Reactor Transient}
\label{sec:mms}
We consider an idealized scenario in which a nuclear reactor, modeled as a 1-d slab $x \in [0,L]$, undergoes a transient induced by
a changing macroscopic absorption cross-section $\Sigma_a(x,t)$ from $t\in [0,1]$ s. We model the time- and space-varying
neutron flux $\phi$ and one-family delayed precursor  $C$ using the neutron diffusion differential equations:
\begin{eqnarray}
\mathcal{P}\left(\phi, \frac{\partial \phi}{\partial t}, \frac{\partial^2 \phi}{\partial x^2}, C\right) &=& \frac{1}{v} \frac{\partial}{\partial t} \phi(x,t) - D \frac{\partial^2}{\partial x^2} \phi(x,t) + \Sigma_a(x,t) \phi(x,t) \nonumber \\ && \qquad  - \frac{\nu\Sigma_f}{k_{\text{crit}}} (1-\beta) \phi(x,t) - \lambda C(x,t) = 0 \label{eqn:P} \\
\mathcal{C}\left(C, \frac{\partial C}{\partial t}, \phi \right) &=& \frac{\partial}{\partial t} C(x,t) - \frac{\beta \nu \Sigma_f}{k_{\text{crit}}} \phi(x,t) + \lambda C(x,t) = 0 \label{eqn:C}
\end{eqnarray}
At $t=0$, the steady-state solutions for $\phi$ and $C$ are well known and given by:
\begin{eqnarray}
\phi(x,0) &=& \phi_0 \sin\left(\frac{\pi x}{L}\right) \label{eqn:phi_ic} \\
C(x,0) &=& \frac{\beta}{\lambda} \frac{\nu\Sigma_f}{k_{\text{crit}}} \phi_0 \sin\left(\frac{\pi x}{L}\right) \label{eqn:C_ic}
\end{eqnarray}
Here, homogeneous Dirichlet boundary conditions are imposed at $x=0$ and $x=L$, such that $\phi(x,t)=0$ for all $t$.

In our work, we consider a particular choice for $\Sigma_a$  that was derived using the method of  manufactured solutions (MMS; see \cite{dawn2026method} for full derivations) so that
both $\phi$ and $C$ can be calculated analytically. In particular, the reactor transient increases the neutron flux $\phi$ by $\alpha t^2 h(x)$,
where $h$ is a degree-4 (quartic) polynomial:
\begin{align}
  \phi(x,t) &= \phi_0 \sin\!\left(\frac{\pi x}{L}\right) + \alpha\, t^2 h(x), \\[4pt]
  C(x,t) &= \frac{\beta\,\nu\Sigma_f}{k_\text{crit}}\left[\frac{\phi_0}{\lambda}\sin\!\left(\frac{\pi x}{L}\right)\left(1 - e^{-\lambda t}\right)
    + \frac{\alpha h(x)}{\lambda^{3}}\left(\lambda^{2}t^{2} - 2\lambda t + 2 - 2e^{-\lambda t}\right)\right]
    + C(x,0)\, e^{-\lambda t}, \label{eqn:C_mms} \\[4pt]
  h(x) &= a_4 x^{4} + a_3 x^{3} + a_2 x^{2} + a_1 x, \label{eqn:quartic} \\[4pt]
  \Sigma_a(x,t) &= \frac{1}{\phi(x,t)}\left[\frac{(1-\beta)\,\nu\Sigma_f}{k_\text{crit}}\,\phi(x,t) + \lambda C(x,t) - \frac{1}{v}\frac{\partial\phi}{\partial t}(x,t) +
  D\,\frac{\partial^{2}\phi}{\partial x^{2}}(x,t)\right] \label{eqn:Sigma_mms}
\end{align}
Equation \ref{eqn:C_mms} is obtained from Equation \ref{eqn:C} using an integrating factor $e^{\lambda t}$ and integration by parts.
Equation \ref{eqn:Sigma_mms} is obtained by rearranging terms of Equation \ref{eqn:P}. In Equation \ref{eqn:quartic} we follow the same  definition of quartic polynomial as in \cite{dawn2026method}, which technically allows for transients that do not vanish at $x=L$; however, in our experiments we always choose values for $a_1,a_2,a_3,a_4$ that enforce the boundary conditions.

\begin{figure}
\begin{center}
\includegraphics[width=.5\textwidth]{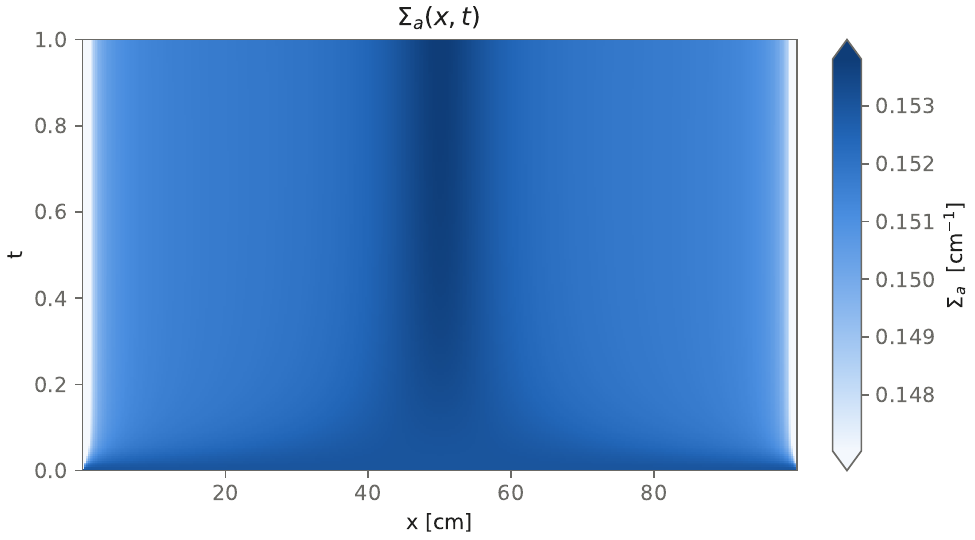}
\end{center}
\caption{Macroscopic absorption cross-section $\Sigma_a(x,t)$ for $x\in[0,L], t\in [0,1]$ for a 1-d slab ($L=100\mathrm{cm}$),
using the same physical constants as in \cite{dawn2026method}.
}
\label{fig:Sigma_a_mms}
\end{figure}

\begin{figure}
\begin{center}
\includegraphics[width=\textwidth]{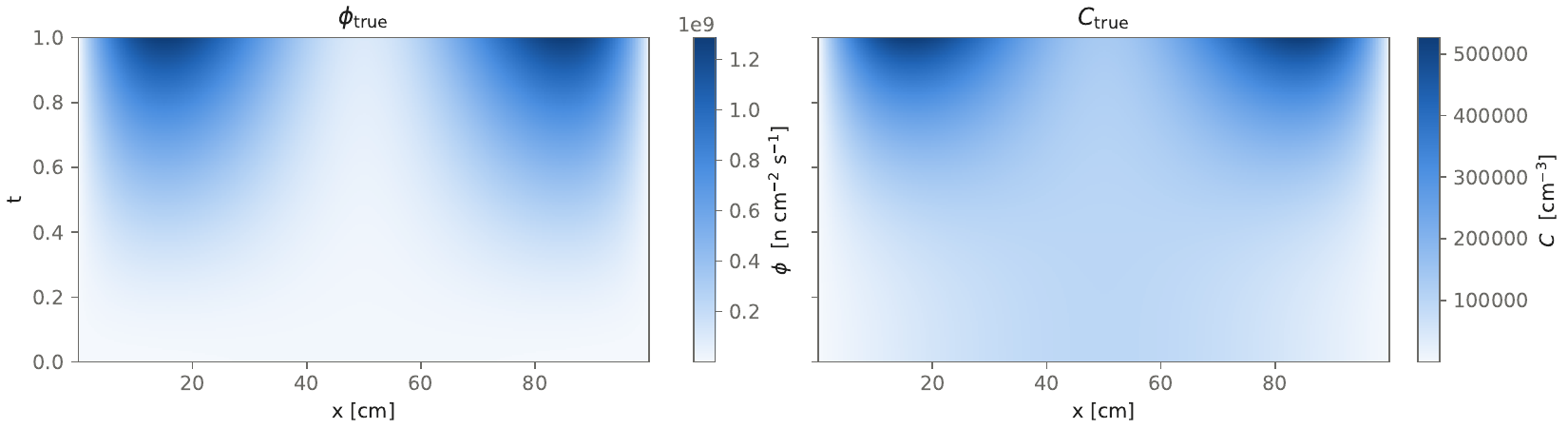}
\end{center}
\caption{Ground-truth (manufactured solution; $\phi_\textrm{true}$) for neutron flux $\phi$ and precursor $C$ in our scenario.
}
\label{fig:phi_and_C_mms}
\end{figure}

Figures \ref{fig:Sigma_a_mms} and Figure \ref{fig:phi_and_C_mms} show an example,
based on the same constants used in \cite{dawn2026method}, of the macroscopic absorption section and corresponding neutron flux and precursor (respectively). These constants are:
$\phi_0 = 6.712805\times10^{6}\ \mathrm{cm^{-2}\,s^{-1}},\quad k_\textrm{crit} = 1.0192791,\quad L = 100\ \mathrm{cm},\quad \alpha = 10^{9}\ \mathrm{cm^{-2}\,s^{-3}},\quad \beta
  = 0.0075,\quad \nu\Sigma_f = 0.156\ \mathrm{cm^{-1}},\quad \lambda = 0.08\ \mathrm{s^{-1}},\quad v = 10^{7}\ \mathrm{cm\,s^{-1}},\quad D = 0.05\ 
  \mathrm{cm},\quad a_4 = -\tfrac{1184}{15L^{4}} \approx -7.893\times10^{-7}\ \mathrm{cm^{-4}},\quad a_3 = \tfrac{2368}{15L^{3}} \approx 1.579\times10^{-4}\ 
  \mathrm{cm^{-3}},\quad a_2 = -\tfrac{1486}{15L^{2}} \approx -9.907\times10^{-3}\ \mathrm{cm^{-2}},\quad a_1 = \tfrac{302}{15L} \approx 0.2013\ \mathrm{cm^{-1}}$.

\section{Training a PINN for $\phi$ and $C$: Initial Attempts}
\label{sec:arch}
Here we describe our initial (and unsuccessful) attempts to train a PINN to solve the problem presented above.  We first considered
training completely separate neural networks for both $\phi$ and $C$. Specifically, we
created a multilayer perceptron (MLP) with 2 input neurons (for $x$ and $t$), 3 hidden layers of 64 neurons, and an output layer with one neuron. We included skip connections \cite{he2016deep} between adjacent hidden layers to improve gradient flow.  This  network has 8577 parameters (weights and biases), and hence there are $8577\times 2 = 17154$ parameters in total.
Alternatively, we explored a ``shared backbone'' architecture consisting of two shared hidden layers followed by 
one separate hidden layer and one output neuron each for $\phi$ and $C$. The motivation here is that, since $\phi$ and $C$ are highly related, they could benefit from shared feature-extraction layers. This architecture contains $12802$ total parameters. 
In both architectures, the spatial input variable $x \in [0,L]$ was first normalized to $\hat{x} = x/L \in [0,1]$, and the temporal input $t$ was already in the range
$[0,1]$.

We tried different sizes for the width and depth of the hidden layers. We also explored different activation functions: For the hidden layers,
we tried  a Gaussian Error Linear Unit (GELU; \cite{hendrycks2016gaussian})
activation function ($a(z) = z \Phi(z)$, where $z$ is the pre-activation value and $\Phi$ is the Gaussian cumulative density function),  as well
as $\tanh$ and SiLU \cite{elfwing2018sigmoid}. For the output layer, 
we tried both an exponential function ($a(z) = \exp(z)$) to force positivity and span a wide range of scale,
and the identity function ($a(z)=z$) to enable the model to predict $0$ at the boundaries more easily.
%(3) Finally, we considered a ``structured ansatz'' (described in more detail in Section \ref{sec:ansatz}) that enforces the initial and boundary conditions by definition, thus removing $\mathcal{I}$ and $\mathcal{B}$ from the loss function.

\subsection{Training}
To simplify notation, we refer jointly to the set of parameters (weights and biases) contained within both neural networks simply as $\theta$, where it is
understood that only certain elements in $\theta$ apply to each network. We denote with $\phi_\theta$ and $C_\theta$ the neutron flux
and precursor as estimated by the neural network(s) parameterized by $\theta$. All calculations were performed using  64-bit floating point.
As the loss function for the neural network(s) to minimize with respect to $\theta$, we tried a standard approach combining the PDE residual loss terms along with initial and boundary losses:
\[
\mathcal{L}(\theta) = \mathcal{R}(\theta) +  \mathcal{I}(\theta) + \mathcal{B}(\theta)
\]
where
\begin{eqnarray*}
\mathcal{R}(\theta) &=& \mathcal{P}(\theta)^2 + \mathcal{C}(\theta)^2 \\
\mathcal{I}(\theta) &=& (\phi_\theta(x,0) - \phi(x,0))^2 + (C_\theta(x,0) - C(x,0))^2 \\
\mathcal{B}(\theta) &=& \frac{1}{2} (\phi_\theta(0,t)^2 + \phi_\theta(L,t)^2)
\end{eqnarray*}
Functions $\mathcal{P}$ and $\mathcal{C}$ were defined in Equations \ref{eqn:P} and \ref{eqn:C},
$\phi(x,0)$ and $C(x,0)$ are the ground-truth  initial conditions given by Equations \ref{eqn:phi_ic} and \ref{eqn:C_ic}, and 
$\phi_\theta$ should vanish at the spatial boundaries.
Loss term $\mathcal{R}$ was computed on a fixed set of 1000 collocation points, pseudo-randomly sampled uniformly from $[0,L] \times [0,1]$.
Terms $\mathcal{I}$ and $\mathcal{B}$ were computed on a fixed set of pseudo-randomly generated points from $[0,L]$ and $[0,1]$, respectively.
All loss terms were averaged over their sets of collocation points.

For the optimizer we used Adam \cite{kingma2014adam} (learning rate $\epsilon=0.001$) for 20,000 iterations, followed by L-BFGS \cite{liu1989limited} for 300 steps with at most 20 inner iterations each, which harnesses approximate second-order information about the loss function. Training was conducted on an NVIDIA TITAN RTX with 24 GB of VRAM.

We evaluated the trained PINNs with the total loss function $\mathcal{L}$ and also the \emph{relative $\phi$ error}, computed as
\begin{equation}
\textrm{RelErr}(\phi_\theta) = \sqrt{ \frac{ \sum_i^N (\phi_\theta(x_i,t_i) - \phi_\text{true}(x_i,t_i))^2}{\sum_i^N \phi_\text{true}(x_i,t_i)^2} }
\label{eqn:rel_phi_err}
\end{equation}
over a fixed $N=200*101=20,200$ grid of points $\{ (x_i,t_i) \}_i^N$ spaced evenly across $[.001, L-.001] \times [0, 1]$.

\subsection{Initial Results}
\label{sec:initial_results}
\begin{figure}
\begin{center}
\includegraphics[width=\textwidth]{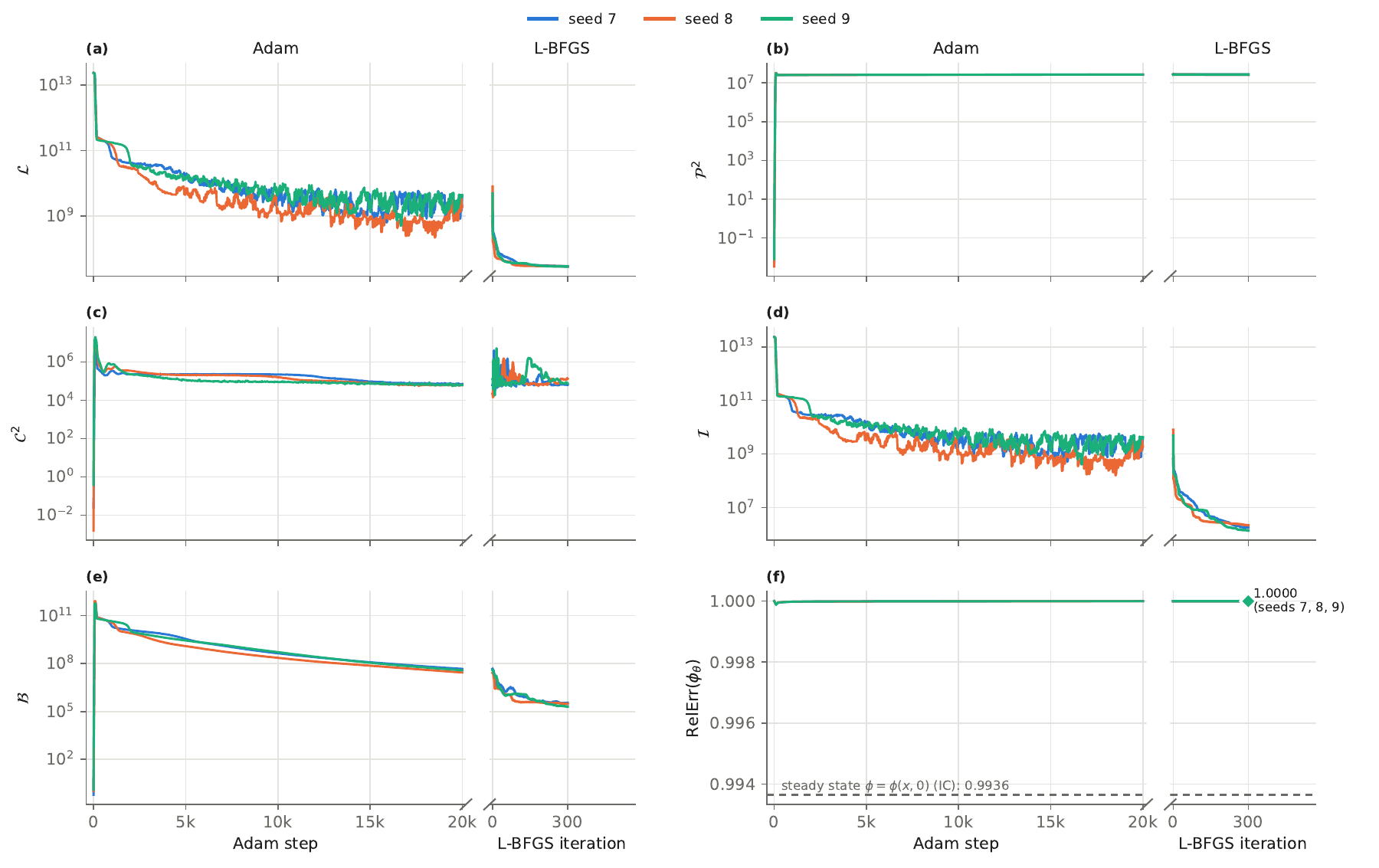}
\end{center}
\caption{Gradient descent during our initial experiments on PINN training, starting from 3 different random seeds, using separate networks to estimate $\phi$ and $C$. Panels (a) through (f) show the total loss,
PDE residual loss for $\phi$, residual loss for $C$,  initial condition loss, boundary condition loss, and relative $\phi$ error, respectively. The first 20,000
iterations are performed with Adam, followed by 300 L-BFGS iterations.}
\label{fig:naive_pinn_training}
\end{figure}

\begin{figure}
\begin{center}
\includegraphics[width=\textwidth]{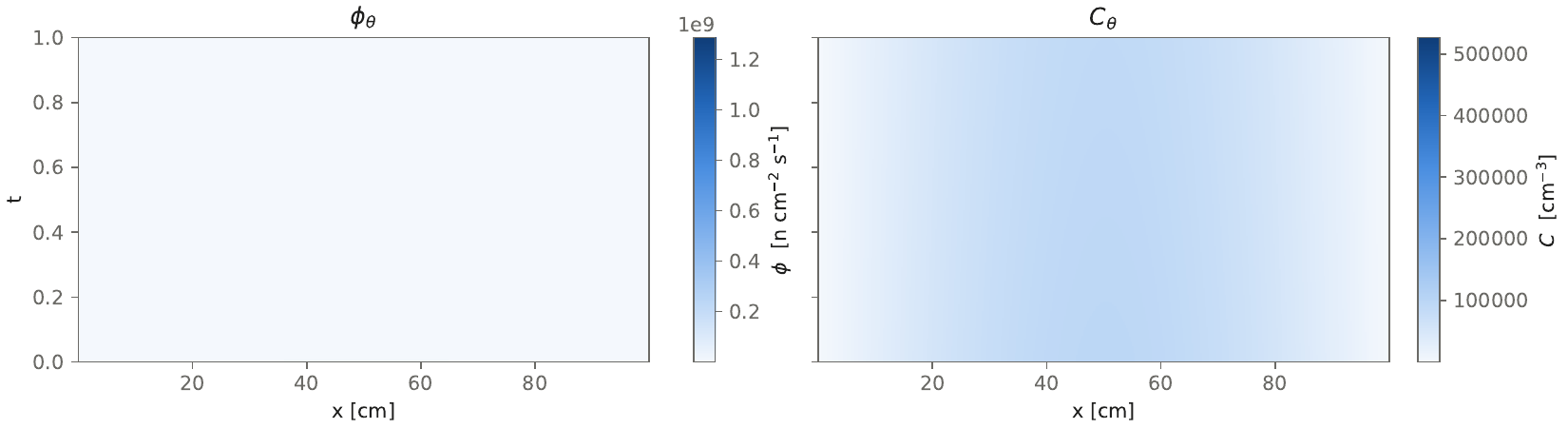}
\end{center}
\caption{Predictions of the flux and precursors from the $\phi_\theta$ and $C_\theta$ whose training is shown in Figure \ref{fig:naive_pinn_training}. The estimated flux $\phi_\theta$ collapses to near-constant predictions for $t>0.1$.}
\label{fig:naive_pinn_heatmap}
\end{figure}

Using all the architectures and variants described above, we tried training PINNs starting from  multiple random seeds for parameter initialization. They all failed catastrophically
(see Figure \ref{fig:naive_pinn_heatmap} for the predictions over the entire 2-d grid):
$\phi_\theta(x,t)$ is approximately zero for all $t>0.1$.  While the PINN can roughly approximate the steady-state flux ($t=0$) and satisfies the boundary
conditions, it provides virtually no useful information for $t>0.1$ and completely fails to recover the shape of the transient. Averaged over
the entire test grid, $\textrm{RelErr}$ is almost $1$. As shown in Figure 
\ref{fig:naive_pinn_training}, the loss value $\mathcal{L}$ does decrease during training, especially during the L-BFGS phase. 
However, almost all of the loss improvement is due to the IC and BC, not the flux and precursor residuals over the spatiotemporal grid.

We considered different possible causes: (1) The IC and BC can exert too much influence on the training process, with the result
that the initial and boundary conditions are approximately satisfied but the PINN is otherwise useless. This motivates
re-weighting the individual loss terms, either  with a hyperparameter search over fixed loss weights, or with dynamically changing weights \cite{wang2021understanding}.
(2) Driving $\mathcal{P}(\theta)$
to 0 requires a precise balancing of the derivatives and values of $\phi$ and $C$. The constants associated with these terms are on vastly different scales,
which can cause some terms in $\mathcal{P}$ to exert a much stronger influence on the neural network gradient than others.
(3) Successful gradient descent on $\mathcal{P}$ may require 
a very accurate estimate of the precursor $C$. But the neural network $C_\theta$ must be learned simultaneously, thus adding noise  to the gradient estimates.
(4) Minimizing the PDE residual requires balancing a sum of terms to equal 0. However, the value and derivatives of $\phi_\theta$ are tied
to each other through the architecture of the neural network. Hence, modifying one derivative by shifting the neural network parameters may inadvertently
change another derivative in the  wrong direction.

Based on hypothesis (1), we tried varying the static weight of the residual loss term for the precursor PDE loss $\mathcal{C}$ using a hyperparameter search, as well as 
a dynamic loss term reweighting technique \cite{wang2021understanding}, whereby each loss term $\mathcal{L}_i$  is weighted to prevent any individual term
from impacting the neural network parameters too much. We also tried gradient ``surgery'' \cite{yu2020gradient}, which modifies
the gradient vectors (i.e., $\frac{\partial \mathcal{L}_i}{\partial \theta}$) from a multi-task learning  objective  function ($\mathcal{L} = \sum_i \mathcal{L}_i$)
so that the individual gradients do not oppose each other. None of these methods substantially improved the quality of the PINN.

Based on hypothesis (2), we tried training a  PINN first on a scenario in which the physical constants
$\phi_0,k_\text{crit},\alpha$, etc.~are all of order
unity, and then annealing them toward the actual problem of interest over a homotopy continuation using a multi-stage training process. This is essentially
a HomPINN \cite{zheng2024hompinns}.  While we were ultimately able to train the PINN successfully in this way, it still required a structured
ansatz for $\phi$ (see next section) and was both complicated and slow.

Finally, based on recent literature showing that PINNs based on multilayer perceptrons are known for exhibiting spectral bias favoring low-frequency components, we tried using Fourier neural networks \cite{tancik2020fourier}. This too was unsuccessful.

See Appendix for results of all these follow-up experiments.

\section{Proposed Method: Multiplicative Ansatz for $\phi$ + Decoupled $C$}
\label{sec:solution}
Our  experiments above guided us to seek an architecture and training method that (1) removes the conflict in satisfying the IC, BC, and residual losses simultaneously; (2)
reduces the estimation error of the precursor $C$ that could adversely impact the training of $\phi_\theta$; and (3) reduces the numeric difficulties
due to large scale differences by training $\phi_\theta$ to estimate a log-multiple of the steady-state flux $\phi(x,0)$ rather than the value of
$\phi$ directly. We thus devised a novel PINN architecture and training method consisting of two components:
(a) A multiplicative ansatz for $\phi$ such that the boundary and initial conditions
are satisfied by definition, and the output is a log-multiple of $\phi(x,0)$; (b) Decoupling the estimation of $C$ from the training of $\phi_\theta$; specifically, we used
Gaussian quadrature to estimate $C$  from $\phi_\theta$
without needing a separate neural network. We describe these components below.

\subsection{Structured Ansatz with Built-in Initial and Boundary Conditions}
\label{sec:ansatz}
Instead of estimating $\phi$ and $C$ with neural networks directly, we can use them to
estimate  a log-multiple of the initial conditions $\phi(x,0)$ and $C(x,0)$:
\begin{eqnarray}
\phi_\theta(x,t) &=& \phi(x,0) \exp(t f_\theta(\tilde{x},t) ) \\
C_\theta(x,t) &=& C(x,0) \exp(t g_\theta(\tilde{x},t) ) \\
\tilde{x} &=& x/L
\end{eqnarray}
where $f$ and $g$ are MLPs with parameters $\theta$, and $\phi(x,0)$ and $C(x,0)$ are the known initial conditions from Equations \ref{eqn:phi_ic} and \ref{eqn:C_ic}.
This formulation naturally yields the initial conditions for $t=0$ and the boundary conditions for $x=0$ or $x=L$. The normalization of $x$ to $\tilde{x}$
ensures that the input to each neural network is between $0$ and $1$, which can accelerate training.
Importantly, this ansatz does not require knowing the maximum flux value in advance: the factor $\exp(t f_\theta(\tilde{x},t) )$
can grow arbitrarily large.

Note that we also tried an additive ansatz for $\phi$ of the form:
\[
\phi_\theta(x,t) = \phi(x,0) + t \frac{x (L-x)}{(L/2)^2} f_\theta(\tilde{x},t) 
\]
This also satisfies the initial and boundary conditions by construction. While we were able eventually to train a PINN
successfully with this approach, it required training over a homotopy continuation \cite{zheng2024hompinns}  in which the
physical coefficients were first set to approximately order unity and then gradually annealed toward their true values. (See Appendix for details.) The multiplicative ansatz resulted in much simpler training, and thus we adopted this approach for subsequent experiments.

\subsection{Differentiable Gaussian Quadrature to Estimate $C$}
For any fixed $\phi$, the precursor $C$ can be solved as an ordinary differential equation using various numerical methods. We thus explored an approach
whereby only $\phi_\theta$ is learned as a neural network, and then $C$ is estimated numerically using Gaussian quadrature. The goal here was to
reduce the deleterious impact of an inaccurate estimate of $C$ when computing the gradient $\frac{\partial \mathcal{P}}{\partial \theta}$.

Based on Equation \ref{eqn:C}, we can derive a quadrature approximation for $C$ using an integrating factor:
\begin{eqnarray}
e^{\lambda t} \frac{\partial}{\partial t} C(x,t) &=& e^{\lambda t} \frac{\beta \nu \Sigma_f}{k_{\text{crit}}} \phi(x,t) - e^{\lambda t} \lambda C(x,t) \\
e^{\lambda t} \frac{\partial}{\partial t} C(x,t) + e^{\lambda t} \lambda C(x,t)  &=& e^{\lambda t} \frac{\beta \nu \Sigma_f}{k_{\text{crit}}} \phi(x,t) \\
\frac{\partial}{\partial t}\left[ e^{\lambda t} C(x,t)\right] &=& e^{\lambda t} \frac{\beta \nu \Sigma_f}{k_{\text{crit}}} \phi(x,t)
\end{eqnarray}
We then integrate both sides from $t=0$ to $t=s$:
\begin{eqnarray}
e^{\lambda s} C(x,s) - e^0 C(x,0) &=& \int_{t=0}^s e^{\lambda t} \frac{\beta \nu \Sigma_f}{k_{\text{crit}}} \phi(x,t) dt \\
C(x,s) &=& e^{-\lambda s} \left[ C(x,0) +\frac{\beta \nu \Sigma_f}{k_{\text{crit}}} \int_{t=0}^s e^{\lambda t}  \phi(x,t) dt \right] \label{eqn:int_factor}
\end{eqnarray}
The integral on the right-hand side of Equation \ref{eqn:int_factor} can be approximated via Gauss-Legendre quadrature with $n_q$ nodes $\{ u_i \}$ and weights $\{ w_i \}$; hence,
\begin{equation}
C_\textrm{quad}(x,t) \approx e^{-\lambda t} \left[ C(x,0) +\frac{\beta \nu \Sigma_f}{k_{\text{crit}}} \sum_{i=1}^{n_q} w_i e^{\lambda u_i}  \phi_\theta(x,u_i) \right]
\label{eqn:quad}
\end{equation}
where we renamed $s$ back to $t$.
Equation \ref{eqn:quad} provides a close approximation to the true $C$ for fixed $\phi$: for the manufactured $\phi$ at $t=1$ (for which
the ground-truth $C$ is known), the relative $C$ error (defined analogously to Equation \ref{eqn:rel_phi_err}) averaged over
200 grid points spaced evenly across $[.001, L-.001]$, is $0.229$ for $n_q=1$ node,
$4.6 \times 10^{-5}$ for $n_q=2$ nodes, and $5\times 10^{-13}$ for $n_q=16$ nodes.

Importantly, the quadrature approximation is end-to-end differentiable in $\theta$, so that $\mathcal{P}(\theta)$ (which involves calculating $C$) can be optimized w.r.t.~$\theta$ using standard backpropagation.
The quadrature approximation allow us to completely eliminate the term $\mathcal{C}(\theta)^2$ from the training loss function. Together  with the structured ansatz,
this means that the only term we need to minimize is $\mathcal{P}(\theta)^2$. We used $n_q=16$ in our experiments.

\subsection{Experiments}
We conducted experiments to investigate the questions: (1) How accurately can we estimate $\phi$ and $C$ using the proposed approach?
(2) Is the decoupling of $C$ using Gaussian quadrature necessary, or can $\phi_\theta$ and $C_\theta$ be trained jointly (either as separate neural networks
or as a combined neural network)?  And if it is necessary, then does the joint training of $\phi_\theta$ and $C_\theta$ fail  due to the estimation error of $C$?

Since the IC and BC are ``baked in'' to the model, the loss function consists of just $\mathcal{P}(\theta)^2$ (when
using the quadrature approximation for $C$) or $\mathcal{P}(\theta)^2 + \mathcal{C}(\theta)^2$ (when estimating both the flux and precursor with a neural network).
We use the same procedure to select collocation points for training, and the same fixed grid of test points for evaluation. We train with Adam
for 20,000 steps, followed by L-BFGS for 300 iterations, and then compute the relative $\phi$ error. We run each experiment with 3 random seeds for
parameter initialization.

\subsection{Results}
% MENTION RESULT WHERE I NOISE QUADRATURE RESULTS AND SHOW THAT LEADS TO FAILURE

\begin{figure}
\begin{center}
\includegraphics[width=\textwidth]{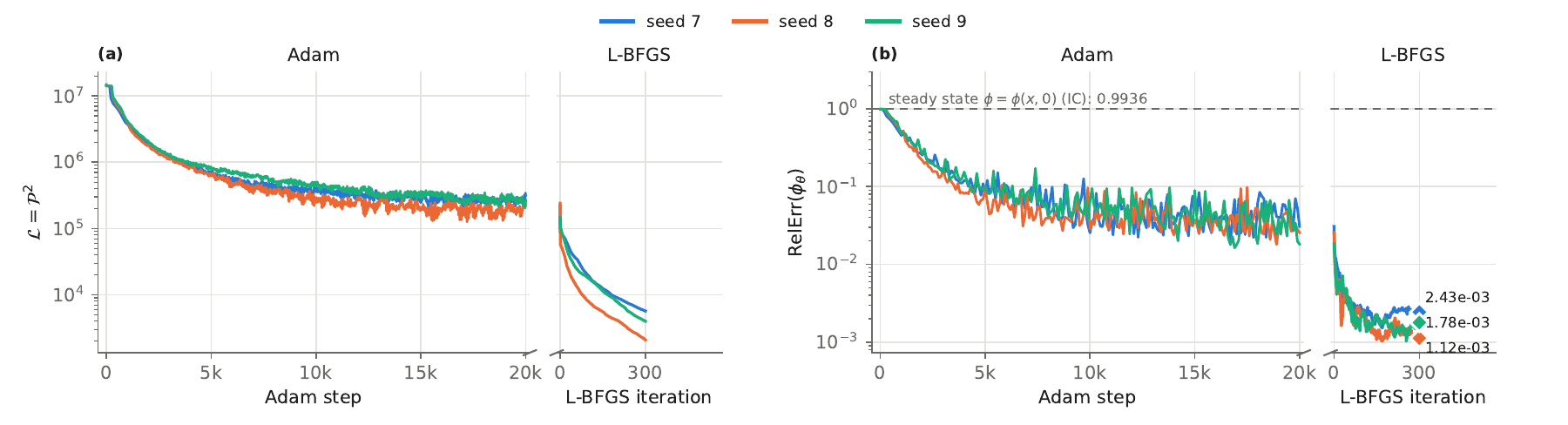}
\end{center}
\caption{Gradient descent of the proposed multiplicative ansatz + decoupled $C$ approach, starting from 3 different random seeds to estimate $\phi$. Panel (a) shows the loss, and panel (b) shows the  relative $\phi$ error. The first 20,000
iterations are performed with Adam, followed by 300 L-BFGS iterations.}
\label{fig:ansatz_pinn_training}
\end{figure}

\begin{figure}
\begin{center}
\includegraphics[width=\textwidth]{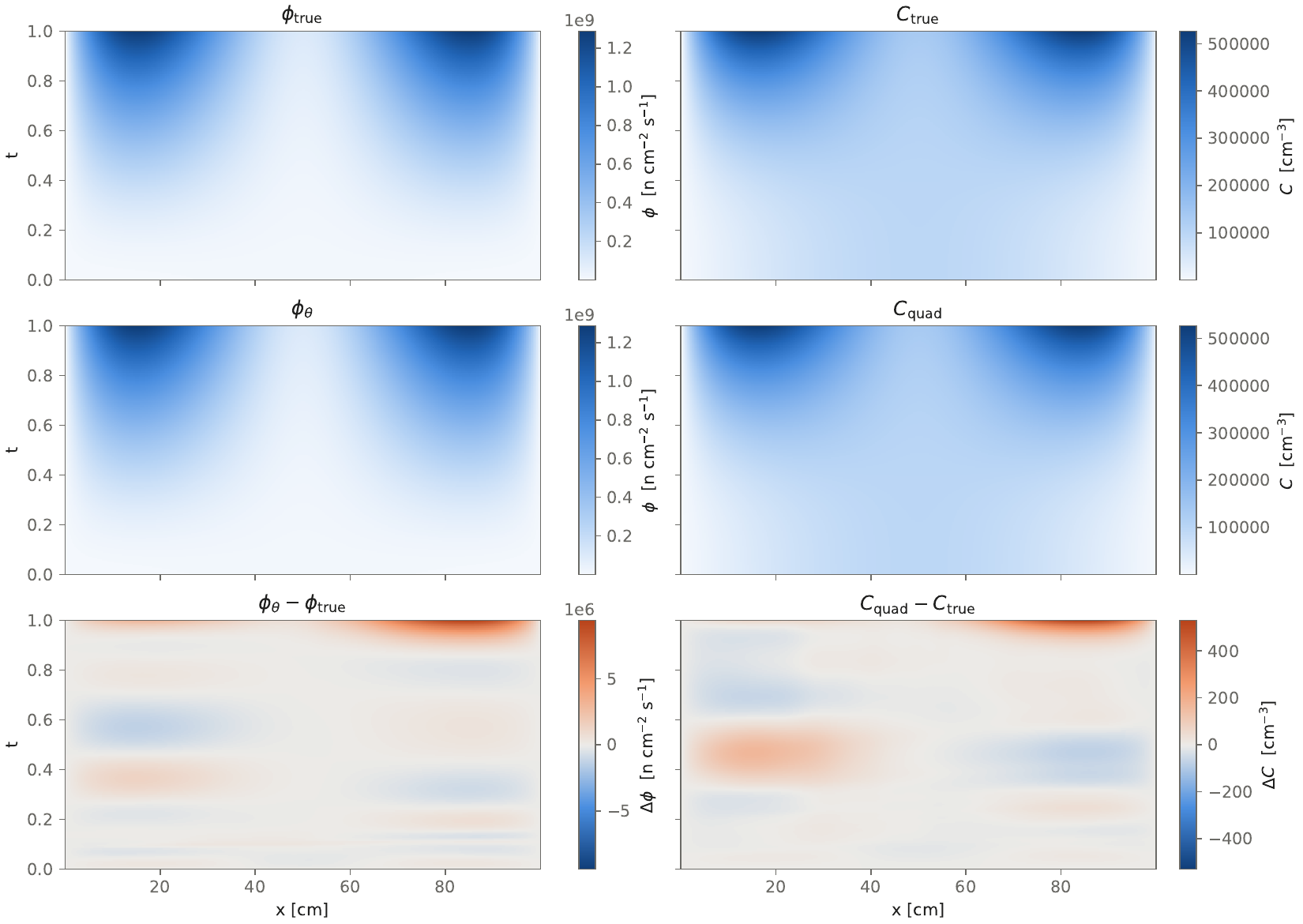}
\end{center}
\caption{Row 1: ground-truth (manufactured solution; $\phi_\textrm{true}$) for neutron flux $\phi$ and precursor $C$ in our scenario.
Row 2: prediction by our proposed  method (structured ansatz and Gaussian quadrature).
Row 3: difference between the ground-truth and predicted values.}
\label{fig:phi_and_C_successful}
\end{figure}

Using the multiplicative ansatz and decoupled $C$ estimation using Gaussian quadrature, we were able to successfully  train a PINN
to reach a relative $\phi$ error less than $2.5 \times 10^{-3}$ starting from all three seeds. The associated training loss
curves are shown in Figure \ref{fig:ansatz_pinn_training}. The L-BFGS post-training helps to reduce the training loss $\mathcal{P}(\theta)^2$ significantly beyond what was achieved with Adam alone. Figure \ref{fig:phi_and_C_successful} shows the predictions of the trained model compared to
the ground-truth $\phi$ and $C$. 

In addition, the proposed method resulted in lower relative $\phi$ error, given the same number of training iterations, compared
to training separate neural networks for $\phi$ and $C$: Using two completely separate neural networks, the latter
approach's best run, starting from 3 seeds, was $0.574$. Using a shared backbone, it worked much better (the lowest
relative $\phi$ error was $2.42\times 10^{-2}$ over the 3 seeds)
but was still not as good as using Gaussian quadrature.

To investigate why quadrature leads to a more accurate solution than training a separate $C_\theta$ network, we try artificially adding
noise to $C_\textrm{quad}$, during the training phase only, and assess the impact on the relative $\phi$ error on the testing data.
In particular, when computing $\mathcal{P}(\theta)$, we replace $C_\textrm{quad}(x,t)$ with $(1+\sigma) C_\textrm{quad}(x,t)$,
where $\sigma$ is Gaussian noise of a given standard deviation. Increasing the standard deviation of this noise from $0$ (our proposed method)
to $0.05$ to $0.5$ quickly erodes the accuracy of the trained PINN from $2.43\times 10^{-3}$ to $2.05\times 10^{-2}$ to $1.14$, respectively. This suggests
that the benefit of the quadrature is that it provides a more accurate estimate of the precursor than a neural network -- which
must be trained simultaneously -- can provide, which in turn benefits the training of $\phi_\theta$.

\section{Proof-of-Concept: Parameterized PINN for Inverse Optimization}
\begin{figure}
\begin{center}
\includegraphics[trim=0 0in 2.75in 0,clip,height=1.8in]{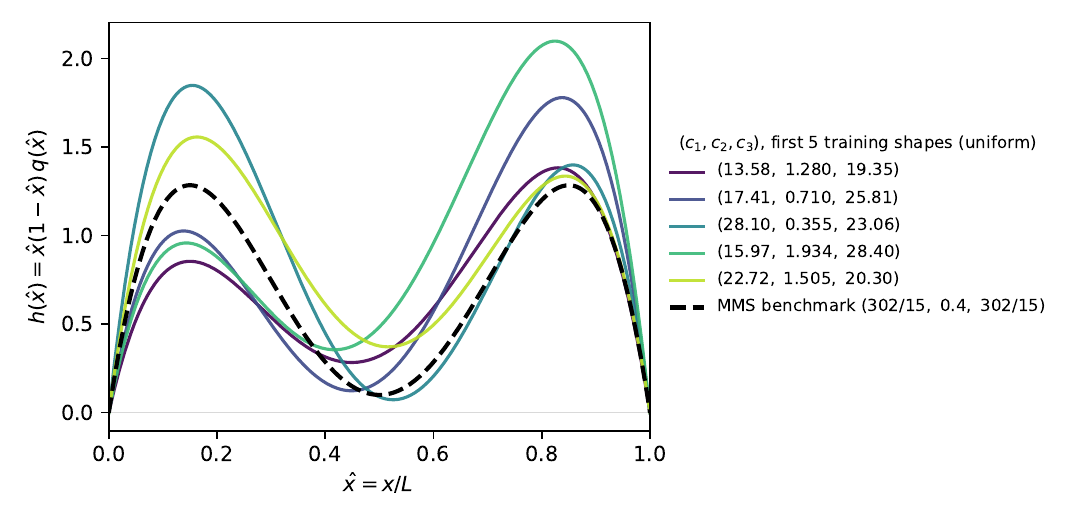}
\includegraphics[height=1.8in]{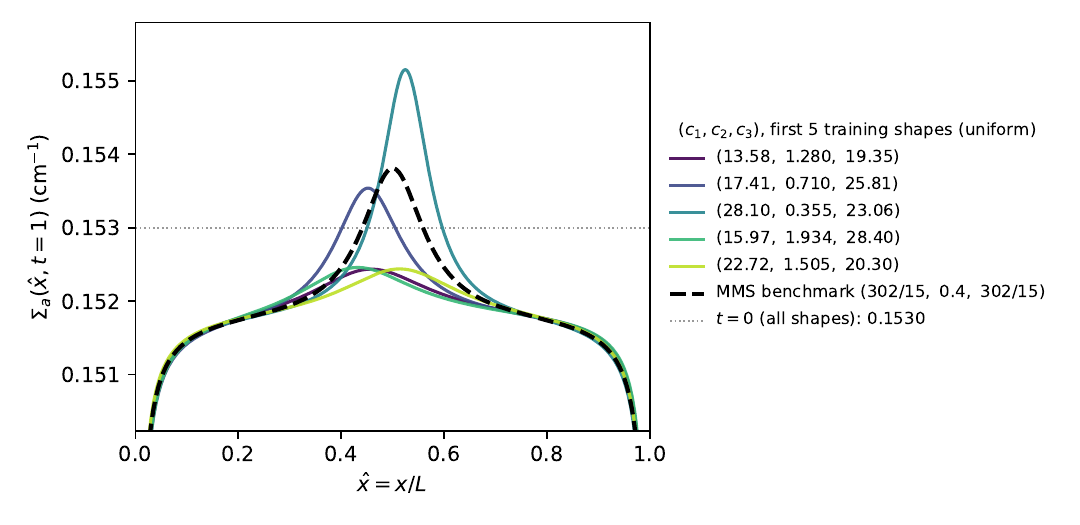}
\caption{(Left) Quartic functions from the family of reactor transients under consideration during the inverse design experiment. (Right) Associated macroscopic absorption cross-sections $\Sigma_a(x,t=1)$.}
\label{fig:quartics}
\end{center}
\end{figure}

The previous experiment shows that it is possible to train a PINN to estimate a spatiotemporally varying neutron flux with high accuracy in an
idealized 1-d slab scenario. Here, we explore one possible extension and application: given a sparse set of $n$ sensor measurements
$\{ (x^{(i)}, t^{(i)}, \phi^{(i)}) \}_{i=1}^n$
of the neutron flux, and given a family of possible flux transients that could have yielded those measurements, how accurately can  the PINN estimate the specific transient that occurred and the
entire flux field? To explore this question, we must first train a single neural network that can estimate the flux for a variety of different
transients.  
Specifically, we train a PINN  $\phi_\theta(c_1, c_2, c_3, x, t)$, where $c_1,c_2,c_3$ describe the shape of the 
flux transient. For the family of transients, we consider quartic
polynomials $h$ (as described in Section \ref{sec:mms}) that vanish at $x=0$ and $x=L$, i.e., polynomials $h$ such that
$h(x) = x(L-x)q(x)$, where $q$ is a quadratic function with three degrees of freedom.
We specify $q$ using Lagrange polynomial interpolation with 3 nodes $(0,c_1), (L/2, c_2), (L, c_3)$.
To train the new $\phi_\theta$, we randomly sample $(c_1,c_2,c_3)$ uniformly from a range of values $[10, 30] \times [0, 2] \times [10, 30]$; these bounds were computed so that the resulting
neutron flux is non-negative and is roughly similar to the coefficients used in \cite{dawn2026method} (see Figure \ref{fig:quartics} for some examples). For each $(c_1,c_2,c_3)$, we randomly sample 100 collocation points $(x,t)$ (rather than 1000, as in the previous experiments) and then minimize $\mathcal{P}(\theta)^2$ as before.

\begin{figure}
\begin{center}
\includegraphics[trim=0 2in 1in 0,width=\columnwidth]{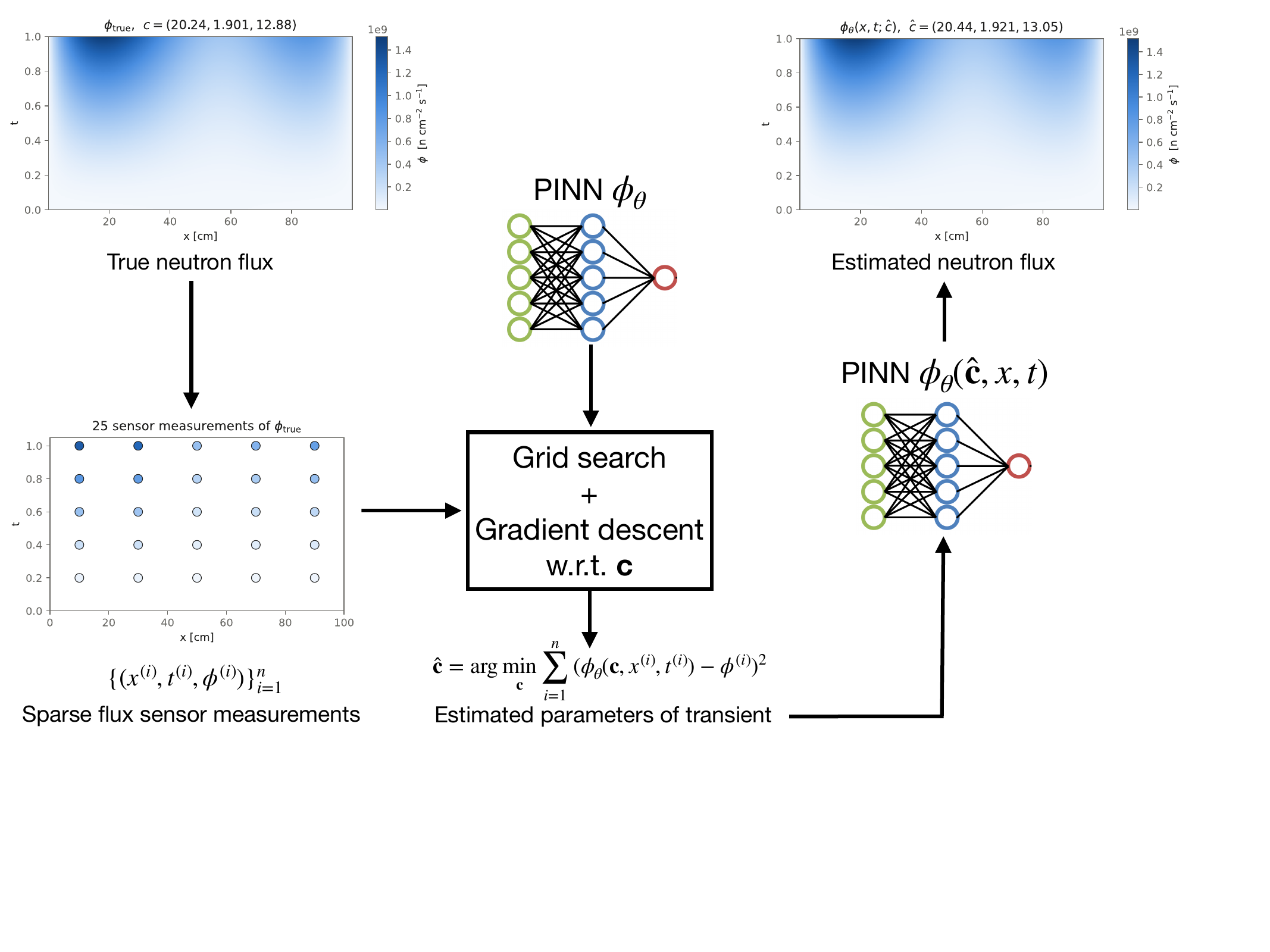}
\caption{Workflow of inverse optimization, using a trained PINN $\phi_\theta$, to infer the parameters of a nuclear reactor transient 
from sparse flux measurements. Given the estimated transient parameters $\mathbf{\hat c}$, the flux for the entire spatiotemporal domain
can be estimated.}
\label{fig:inverse_workflow}
\end{center}
\end{figure}

After training, we randomly select coefficients $(c_1,c_2,c_3)$ from the ranges specified above and then use the PINN 
to estimate them using
a sparse set (we chose $n=5*5=25$, deterministically sampled over a fixed grid over $[0,L] \times [0,1]$
spatiotemporal grid) of simulated neutron flux measurements. For simplicity, the sensor values are just the exact flux values obtained
from the manufactured solution. Given the sensor values, we  seek to identify the particular values $c_1,c_2,c_3$ they came from. In particular, (1) we 
perform a grid search (we use a  grid of $21\times 21\times 21$ points spaced uniformly over the possible values for $c_1,c_2,c_3$) to identify promising areas (i.e., low sum of squared errors) for finer-grained exploration. Then, starting from the most promising grid location, (2) we use L-BFGS to conduct gradient descent on $\phi_\theta(c_1,c_2,c_3,x,t)$
on the  coefficients $c_1,c_2,c_3$ while keeping the neural network parameters $\theta$ frozen, with the goal
of minimizing the sum of squared errors of the flux estimated by the PINN compared to the sensor values. Finally, once 
$(c_1,c_2,c_3)$ have been estimated, we use $\phi_\theta(c_1,c_2,c_3,x,t)$ to estimate the flux field across the entire
spatiotemporal domain and then compute the relative $\phi$ error (similar to previous experiments). This workflow is illustrated in Figure \ref{fig:inverse_workflow}.

Using this workflow, we assessed the flux inference accuracy over a set of 33 different reactor transients (corresponding to different tuples $(c_1,c_2,c_3)$), none of which were used for training the PINN.
The relative $\phi$ error was calculated over the same set of $20,200$ grid points as
in earlier experiments.

\subsection{Results}
The median relative $\phi$ error, over all 33 runs, was $3.06 \times 10^{-3}$, and the maximum error was $1.48\times 10^{-2}$. In terms of run-time cost, each run  took an average of $0.44$ s on our GPU, where the grid search contributed $0.021$ s and the L-BFGS optimization contributed $0.408$ s.
An example of the inferred flux versus the ground-truth flux
is shown in Figure \ref{fig:inverse_workflow}.

\section{Conclusion}
We have demonstrated an architecture and methodology to train a physics-informed neural network (PINN) to model a nuclear reactor transient over a 1-d slab.
Key elements of the approach include (1) a multiplicative ansatz in which the initial and boundary conditions are satisfied by definition; (2)
decoupling the estimation of $C$, via Gaussian quadrature, from the training of the $\phi_\theta$ neural network; and (3) L-BFGS optimization following
Adam-based gradient descent. Using the proposed approach,
the flux can be estimated with a relative $\phi$ error of less than $2.5\times  10^{-3}$.
This result expands the sets of conditions in which PINNs have been shown to successfully estimate neutron fluxes in idealized reactor scenarios.
Finally, we showed a proof-of-concept of how a PINN, when it additionally takes a parameter specifying the shape of a flux transient from a quartic
family of transients, can be used for inverse optimization. In particular, given a sparse set of measurements, the flux  over a dense spatiotemporal domain
can be estimated automatically.

The success of this work on the simplified slab reactor inspires future objectives on more realistic reactors and transient scenarios. The capability to rapidly predict flux profiles based on a pre-trained neural network and partially observed system status (sensors) is highly desirable for online monitoring \& control and digital twins. In particular, in the future, the PINN could  be optimized on  high-fidelity training data such as results from transport code systems like MPACT to handle more realistic scenarios.

Data Availability Statement: The data that support the findings of this study are available from the corresponding author, JW, upon reasonable request.

Declaration of Generative AI Use: Claude (Opus 5.5) was used to generate the Python code used to implement the neural network models, train them, and visualize the results; this code was verified by the first author for correctness. All experiments and key ideas were designed solely by the authors themselves. No AI was used to write any part of the manuscript.

\pagebreak
\bibliographystyle{ans_js}
\bibliography{paper}

\appendix

\section{Appendix: Additional Results}
As mentioned in Section \ref{sec:initial_results}, we conducted many follow-up experiments based on our hypotheses as to why our initial
PINN training failed: (1) Hyperparameter search over the learning rate of the Adam optimizer and the
loss weight of the precursor PDE residual $\mathcal{C}^2$. This was performed on both the decoupled and shared-trunk architectures.
(2) Architecture search of the neural networks, including the number of neurons in the hidden layer,  the activation function of the neurons in the hidden layers, and whether a Fourier feature neural network (FFNN) was implemented instead of a multi-layer perceptron (MLP). (3) Gradient
modification schemes for multi-task learning, including gradient surgery \cite{yu2020gradient} and dynamic loss reweighting (see details below). 

Dynamic loss term reweighting \cite{wang2021understanding}, whereby each loss term $\mathcal{L}_i$  is weighted to prevent any individual term
from impacting the neural network parameters too much. Specifically, their techniques enforces that, for every loss term $i>1$, 
\[\textrm{avg}_j \left| \frac{\partial \mathcal{L}_i}{\partial \theta_j} \right| \approx \max_j \left| \frac{\partial \mathcal{L}_1}{\partial \theta_j} \right|
\]
where $\theta_j$ represents a specific parameter in the neural network. The loss weights are re-computed using an exponential moving average (with hyperparameter $\alpha$) every 120 gradient descent updates.  In their setting $\mathcal{L}_1$ was the PINN residual loss and the other loss terms enforced initial and boundary conditions as well as data-driven loss terms. We adapted their method so that $\mathcal{L}_1$ was the residual loss for $\phi$ and $\mathcal{L}_2$ was the residual loss for $C$. (Since our architecture enforces the initial and boundary conditions by definition, we had no need for additional loss terms.)

Results of all these experiments are shown in Table \ref{tab:appendix-variations}.
The table shows 
variations on the initial-attempt PINN (separate MLPs for $\phi$ and $C$, with $\exp$ or linear output, loss $\mathcal{P}^2 + \mathcal{C}^2 + \mathcal{I} + \mathcal{B}$). Entries are the relative $\phi$ error (Equation~\ref{eqn:rel_phi_err}) on the $200\times101$ grid after 20{,}000 Adam steps followed by 300 L-BFGS steps; the steady state $\phi(x,0)$ scores $0.9936$. Unless varied, each line shows the result for  decoupled networks of width 64 and depth 2, GELU, Adam lr $10^{-3}$, all loss weights 1, float64, seed 7. Panel (a) shows hyperparameter search over the Adam learning rate and the static weight $w_{\mathcal{C}}$ on $\mathcal{C}^2$ (applied in both stages). Panel (b) shows architecture search; FFNN $\sigma$: Gaussian random Fourier features of $(x/L, t)$ with scale $\sigma$. (c) Gradient editing during Adam (PCGrad \cite{yu2020gradient}; dynamic reweighting \cite{wang2021understanding} with $\mathcal{P}^2$ as reference, updated every 120 steps, $\alpha=0.9$); L-BFGS then minimizes the unweighted sum.

% Generated by: python3 -m simplified.make_appendix_tables -- do not edit by hand.
\begin{table}[htbp]
\centering
\footnotesize
\setlength{\tabcolsep}{4pt}
\caption{Results (relative $\phi$ error) of additional experiments on hyperparameter search, architecture search,  and gradient editing.}
\label{tab:appendix-variations}
\textbf{(a) Hyperparameter search}\par\smallskip
\begin{tabular}{lllcc}
\toprule
Model & lr & $w_{\mathcal{C}}$ & $\exp$ output & linear output \\
\midrule
Decoupled & $10^{-5}$ & $1$ & 1.0000 & 1.0000 \\
Decoupled & $10^{-4}$ & $1$ & 1.0000 & 1.0000 \\
Decoupled & $3\times10^{-4}$ & $1$ & 1.0000 & 0.9999 \\
Decoupled & $10^{-3}$ & $1$ & 1.0000 & 0.9999 \\
Decoupled & $3\times10^{-3}$ & $1$ & 1.0000 & 0.9999 \\
Decoupled & $10^{-2}$ & $1$ & 1.0000 & 0.9999 \\
Decoupled & $10^{-3}$ & $10^{-7}$ & 1.0000 & 0.9999 \\
Decoupled & $10^{-3}$ & $10^{-5}$ & 1.0000 & 0.9999 \\
Decoupled & $10^{-3}$ & $10^{-4}$ & 1.0000 & 0.9999 \\
Decoupled & $10^{-3}$ & $10^{-2}$ & 1.0000 & 0.9999 \\
Decoupled & $10^{-3}$ & $10^{2}$ & 1.0000 & 0.9999 \\
Decoupled & $10^{-3}$ & $10^{4}$ & 1.0000 & 0.9999 \\
\midrule
Shared trunk & $10^{-5}$ & $1$ & 1.0000 & 1.0000 \\
Shared trunk & $10^{-4}$ & $1$ & 1.0000 & 1.0000 \\
Shared trunk & $3\times10^{-4}$ & $1$ & 1.0000 & 0.9998 \\
Shared trunk & $10^{-3}$ & $1$ & 1.0000 & 0.9999 \\
Shared trunk & $3\times10^{-3}$ & $1$ & 1.0000 & 0.9999 \\
Shared trunk & $10^{-2}$ & $1$ & 1.0000$^\dagger$ & 0.9998 \\
Shared trunk & $10^{-3}$ & $10^{-7}$ & 1.0000 & 0.9999 \\
Shared trunk & $10^{-3}$ & $10^{-5}$ & 1.0000 & 0.9999 \\
Shared trunk & $10^{-3}$ & $10^{-4}$ & 1.0000 & 0.9999 \\
Shared trunk & $10^{-3}$ & $10^{-2}$ & 1.0000 & 0.9999 \\
Shared trunk & $10^{-3}$ & $10^{2}$ & 1.0000 & 0.9999 \\
Shared trunk & $10^{-3}$ & $10^{4}$ & 1.0000 & 0.9999 \\
\bottomrule
\end{tabular}
\par\bigskip
\textbf{(b) Architecture search}\par\smallskip
\begin{tabular}{lllllcc}
\toprule
Network & Width & Depth & Activation & Params & $\exp$ output & linear output \\
\midrule
MLP & 64 & 2 & GELU & 17{,}154 & 1.0000 & 0.9999 \\
MLP & 64 & 3 & GELU & 25{,}474 & 1.0000 & 1.0000 \\
MLP & 64 & 4 & GELU & 33{,}794 & 1.0000 & 1.0000 \\
MLP & 128 & 2 & GELU & 67{,}074 & 1.0000 & 0.9999 \\
MLP & 128 & 3 & GELU & 100{,}098 & 1.0000 & 1.0000 \\
MLP & 128 & 4 & GELU & 133{,}122 & 1.0000 & 0.9999 \\
MLP & 256 & 2 & GELU & 265{,}218 & 1.0000 & 1.0000 \\
MLP & 256 & 3 & GELU & 396{,}802 & 1.0000 & 1.0000 \\
MLP & 256 & 4 & GELU & 528{,}386 & 1.0000 & 0.9999 \\
\midrule
MLP & 64 & 2 & Tanh & 17{,}154 & 1.0000 & 1.0001 \\
MLP & 64 & 2 & SiLU & 17{,}154 & 1.0000 & 1.0000 \\
\midrule
FF $\sigma=1$ & 64 & 2 & GELU & 25{,}090 & 1.0000 & 0.9997 \\
FF $\sigma=3$ & 64 & 2 & GELU & 25{,}090 & 0.9999 & 0.9982 \\
FF $\sigma=10$ & 64 & 2 & GELU & 25{,}090 & 0.9999 & 0.9981 \\
\bottomrule
\end{tabular}
\par\bigskip
\textbf{(c) Gradient editing}\par\smallskip
\begin{tabular}{lcc}
\toprule
Gradient editing & $\exp$ output & linear output \\
\midrule
None (static, all weights 1) & 1.0000 & 0.9999 \\
PCGrad & 1.0000 & 0.9942 \\
Dynamic reweighting & 1.0000 & 1.0000 \\
\bottomrule
\end{tabular}
\par\smallskip{\scriptsize $^\dagger$Stopped early on a non-finite loss; last finite weights kept.}
\end{table}

\section{Additive Ansatz + Homotopy Continuation}
As mentioned in Section \ref{sec:ansatz},  we also explored an additive ansatz for $\phi_\theta$ in combination with Gaussian quadrature to model $C$. We were able to successfully train a PINN for our chosen scenario but doing so required constructing a homotopy continuation (with parameter $\tau$) between a configuration of physical parameters ($v$, $D$, $k_\textrm{crit}$, etc.)  that are approximately on the same scale ($\tau=1$) to the actual configuration of interest ($\tau=0$, corresponding to the values given at the end of Section \ref{sec:mms}). 
The continuation is shown in Table \ref{tbl:continuation}. 
We progressively trained a sequence of 4 PINNs, starting from $\tau=0.222$ to  $\tau=0$. At each new $\tau$ value, we initialized the neural network weights at
their values at the end of training from the previous $\tau$ iteration.

\begin{table}[htbp]
    \centering
    \caption{Continuation schedule that reaches the benchmark constants ($\tau=0$). The network is trained from scratch at $\tau=0.222$, then each later row is
  warm-started from the previous row's trained weights. Constants follow $\theta(\tau) = \theta_0^{1-\tau}\theta_1^{\tau}$ ($\theta_0$: benchmark, $\theta_1$:
  order-unity values at $\tau=1$); $L$ is held fixed.}
    \label{tbl:continuation} 
    \resizebox{\textwidth}{!}{%
    \begin{tabular}{c ccccccccc}
      \toprule
      $\tau$ & $\phi_0$ & $k_{\mathrm{crit}}$ & $\alpha$ & $\beta$ & $\nu\Sigma_f$ & $\lambda$ & $v$ & $D$ & $L$ \\
      \midrule
      0.222 & $1.838\times 10^{5}$ & $1.038$ & $1.038\times 10^{7}$ & $1.788\times 10^{-2}$ & $2.738\times 10^{-1}$ & $1.488\times 10^{-1}$ & $2.935\times 10^{5}$ &
  $8.706\times 10^{-2}$ & 100 \\
      0.111 & $1.111\times 10^{6}$ & $1.029$ & $1.019\times 10^{8}$ & $1.158\times 10^{-2}$ & $2.067\times 10^{-1}$ & $1.091\times 10^{-1}$ & $1.713\times 10^{6}$ &
  $6.598\times 10^{-2}$ & 100 \\
      0.0555 & $2.731\times 10^{6}$ & $1.024$ & $3.192\times 10^{8}$ & $9.319\times 10^{-3}$ & $1.796\times 10^{-1}$ & $9.342\times 10^{-2}$ & $4.139\times 10^{6}$ &
  $5.744\times 10^{-2}$ & 100 \\
      0 & $6.713\times 10^{6}$ & $1.019$ & $1.000\times 10^{9}$ & $7.500\times 10^{-3}$ & $1.560\times 10^{-1}$ & $8.000\times 10^{-2}$ & $1.000\times 10^{7}$ &
  $5.000\times 10^{-2}$ & 100 \\
      \bottomrule
    \end{tabular}}
  \end{table}

Using this approach, we were able to train a PINN with a relative $\phi$ error of $4.31 \times 10^{-4}$. While this  is actually better than the error obtained with the multiplicative ansatz, the comparison is not completely fair since the additive ansatz likely  benefited from 4 times as many Adam and L-BFGS iterations during the multi-stage training.

\pagebreak
\section*{Acknowledgments}
No funding sources to report.

\end{document}